\documentclass{article}

\usepackage{microtype}
\usepackage{graphicx,booktabs}
\usepackage[table]{xcolor}
\usepackage{amsmath,amssymb}
\usepackage{hyperref}
\usepackage[preprint]{icml2027}

\icmltitlerunning{StickRUA: From Mind to Humanoid Motion with Stick Figures}

\begin{document}

\twocolumn[
  \icmltitle{StickRUA: From Mind to Humanoid Motion with Stick Figures}

  \icmlsetsymbol{corresponding}{\textdagger}
  \begin{icmlauthorlist}
    \spaceskip=2pt\relax
    \icmlauthor{Liang Qin}{ustc,agibot}
    \icmlauthor{Haolin Song}{agibot}
    \icmlauthor{Sen Xu}{agibot}
    \icmlauthor{Delong Li}{agibot}
    \icmlauthor{Min Wang}{iai,corresponding}
    \icmlauthor{Wengang Zhou}{ustc}
    \icmlauthor{Zhihui Peng}{agibot,corresponding}
    \icmlauthor{Houqiang Li}{ustc}
  \end{icmlauthorlist}
  \icmlaffiliation{ustc}{University of Science and Technology of China (ustc.edu), China}
  \icmlaffiliation{agibot}{AGIBOT Innovation (Shanghai) Technology Co., Ltd. (agibot.com), China}
  \icmlaffiliation{iai}{Institute of Artificial Intelligence, Hefei Comprehensive National Science Center (iai.ustc.edu.cn), China}
  \icmlkeywords{Robot-use agents, humanoid robots, whole-body control}
  {\begin{minipage}{\textwidth}
    \centering
    \includegraphics[width=\linewidth]{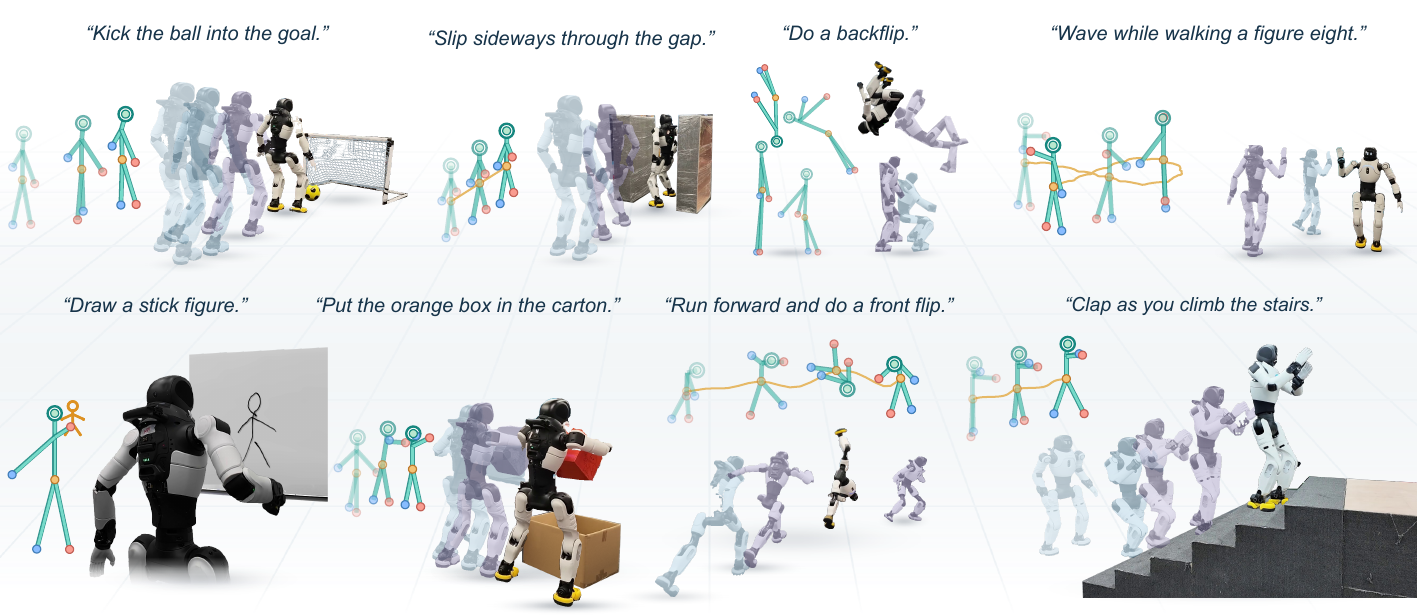}
    \captionsetup{hypcap=false}
    \captionof{figure}{StickRUA translates each instruction into a timed stick-figure trajectory and selects the feedback used to track it.
    Translucent poses show motion over time in eight independent demonstrations on a physical humanoid.
    A single policy supports precise whole-body control, highly dynamic motion, and traversal across varied terrain.}
    \label{fig:teaser}
  \end{minipage}}
  \vskip 0.1in
]
% Preprint affiliations and author roles.
\makeatletter
\begingroup
  \let\thefootnote\relax
  \let\@footnotetext\H@@footnotetext
  \footnotetext{\hspace*{-\footnotesep}%
    \textsuperscript{1}\csname @affilname1\endcsname.
    \textsuperscript{2}\csname @affilname2\endcsname.
    \textsuperscript{3}\csname @affilname3\endcsname.\\
    Project Lead: Haolin Song.\quad
    \textsuperscript{\textdagger}Corresponding authors.}
  \global\icml@noticeprintedtrue
\endgroup
\makeatother

\begin{abstract}
Robot-use agents bring pretrained reasoning to embodied tasks, yet directing the whole body of a humanoid remains challenging.
Task-level commands leave the coordination of body parts underspecified, while joint control requires responses to balance and contact disturbances at rates beyond current reasoning models.
We present StickRUA, a framework that lets a reasoning agent (System~2) program whole-body motion directly from language and onboard observations.
The agent queries scene geometry, writes synchronized trajectories for the head, pelvis, wrists, and ankles of a stick figure, and uses the observed outcome of each stage to generate the next motion.
A unified policy, StickMimic (System~0), learns to execute these programs by preserving all six trajectories while adapting tracking feedback to the physical demands of precise interaction, highly dynamic motion, and terrain traversal.
Across six task categories, StickRUA achieves 91.9\% success in simulation compared with 56.8\% for the strongest baseline, and 83.1\% on a physical humanoid.
\mbox{Project~page: \href{https://stickrua.github.io/}{stickrua.github.io}}.
\end{abstract}

\section{Introduction}
\label{sec:intro}

General-purpose humanoid intelligence depends on turning an understanding of a task and its surroundings into coordinated whole-body behavior.
Vision-language-action (VLA) models and world action models (WAMs) pursue this goal by learning action generation from multimodal data, but extending them to new humanoid behaviors often requires additional robot data or adaptation~\cite{kim2024openvlaopensourcevisionlanguageactionmodel,nvidia2025gr00tn1openfoundation,ye2026worldactionmodelszeroshot}.
Rapid advances in pretrained reasoning models offer another source of generalization through visual understanding, spatial reasoning, and program synthesis~\cite{huang2023voxposercomposable3dvalue,huang2024rekepspatiotemporalreasoningrelational}.
Robot-use agents (RUAs) bring these capabilities into robot operation through perceptual tools and executable programs, supporting new tasks without task-specific policy training~\cite{liang2023codepolicieslanguagemodel,chu2026openruarobotuseagentszeroshot,yuan2026democratizingrobotuseagentsunified}.
For humanoids, this opens a route to acquiring new whole-body behaviors by letting a pretrained agent reason about and specify the required movement~\cite{choi2026hugollmswholebodypolicy,ren2026atlasagenticharnesswholebody,xu2026sparsetobodyautomatedlocomanipulationgeneration}.

Realizing this route requires giving the agent meaningful control over the humanoid's body.
Task-level commands leave the spatial and temporal coordination of body parts to downstream policies, restricting how directly the agent expresses the motion a task requires.
Joint-level commands expose that detail but demand high-frequency feedback and continuous handling of balance and contact constraints beyond the real-time capabilities of current reasoning models.
Learned whole-body controllers supply the motor coordination needed for physical execution~\cite{liao2025beyondmimicmotiontrackingversatile,luo2026sonicsupersizingmotiontracking,liao2026supermimicscalinghumanoidwholebody}, yet an agent-facing controller must also accommodate requirements that change across tasks and environments.
A reach requires accurate placement in the scene, a jump requires coordinated takeoff and landing, and stair climbing requires adapting foot placement to successive treads~\cite{allshire2025visualimitationenablescontextual,robotics2026anchor1precisestable,zhang2026steerwbcprecisesteerablewholebody}.
The challenge is to preserve the agent's control over motion intent while giving one policy the freedom and feedback to realize it under these different execution conditions.

To address this, we propose \textbf{StickRUA}, a framework for direct whole-body control of humanoids by a robot-use agent.
Our central idea is to let a pretrained reasoning model (System~2) write an executable description of how the body should move.
In a single motion program, the agent jointly specifies synchronized pose trajectories for the head, pelvis, both wrists, and both ankles of a stick figure.
For instance, to draw while squatting, the agent specifies the wrist path in a fixed frame and synchronizes the vertical motion of the pelvis with individual strokes.
The agent thus determines the coordination that defines the task without a separate learned policy (System~1) translating language into motion.

StickRUA integrates this representation into a closed loop from perception to physical execution.
The harness lets the agent measure scene geometry, consult examples of basic movements, and generate a motion program for the current scene.
After execution, the agent uses the observed outcome to write the next program.
This allows a later reach to depend on where the robot actually stopped and what it now sees.

We co-design the stick-figure interface and a unified whole-body policy, \textbf{StickMimic} (System~0), around a distinction between the motion the agent specifies and the deviations the robot must correct.
StickMimic encodes all six trajectories together to capture their spatial and temporal coordination.
A separate feedback path uses the tracking condition selected by the agent to determine which pose errors to correct and which terrain observations to use.
We train the same policy with rewards tailored to each condition, enabling precise interaction with objects, highly dynamic motion without global localization, and terrain-adaptive foot placement.

We evaluate StickRUA in simulation and on physical humanoids across diverse scenes and task types, including coordinated locomotion and gesture, perception-guided navigation and obstacle negotiation, precise end-effector control, object interaction, terrain traversal, highly dynamic motion, and long-horizon tasks.
StickRUA achieves \textbf{91.9\%} success in simulation, compared with 56.8\% for the strongest baseline, and \textbf{83.1\%} on a physical humanoid.
Ablations show that geometric queries improve object interaction, replanning from fresh observations improves multi-stage execution, and adaptive tracking improves terrain traversal and dynamic motion.

\section{Related Work}
\label{sec:related}

\subsection{Agentic humanoid control}

Vision-language-action models learn to generate robot actions from instructions and visual observations~\cite{brohan2023rt2visionlanguageactionmodelstransfer,kim2024openvlaopensourcevisionlanguageactionmodel,black2026pi0visionlanguageactionflowmodel,intelligence2025pi05visionlanguageactionmodelopenworld,nvidia2025gr00tn1openfoundation}.
World action models draw on video pretraining to predict actions and their visual consequences~\cite{kim2026cosmospolicyfinetuningvideo,ye2026worldactionmodelszeroshot}.
A complementary approach to generalization uses pretrained reasoning at deployment to specify new behaviors through a robot's control interface.
In manipulation, agents select skills from visual and language context~\cite{ahn2022icanisay,huang2022innermonologueembodiedreasoning,driess2023palmeembodiedmultimodallanguage}, generate control programs~\cite{liang2023codepolicieslanguagemodel}, and express spatial objectives through value maps or keypoint constraints~\cite{huang2023voxposercomposable3dvalue,huang2024rekepspatiotemporalreasoningrelational}.
Robot-use harnesses integrate perception and execution tools so that agents refine these specifications from observations~\cite{chu2026openruarobotuseagentszeroshot,yuan2026democratizingrobotuseagentsunified}.

For humanoids, the interface determines how much of the whole-body motion the agent specifies.
HomeBody and KINO select skills and pose goals, respectively~\cite{huh2026homebody,chen2026kinokeyframeinterfacevlm}.
HuGo generates closed-loop programs for locomotion and manipulation~\cite{choi2026hugollmswholebodypolicy}, while ATLAS adapts human motion from video to the observed scene~\cite{ren2026atlasagenticharnesswholebody}.
SParseToBody lets agents generate sparse whole-body trajectories and refine them through simulation~\cite{xu2026sparsetobodyautomatedlocomanipulationgeneration}.
KPI pairs wrist references with directional force and compliance objectives for arm contact~\cite{wang2026kpipromptable}.
StickRUA extends agent-generated trajectories to a closed loop on a physical humanoid. The agent measures the scene, programs coordinated movement, and revises subsequent motion from observed outcomes through a single whole-body policy.
\subsection{Humanoid motion tracking}

Physics-based imitation learns whole-body coordination from motion references~\cite{peng2018deepmimicexampleguideddeepreinforcement,luo2023perpetualhumanoidcontrolrealtime}.
Humanoid trackers transfer expressive and agile motion to hardware~\cite{fu2024humanplushumanoidshadowingimitation,ji2025exbody2advancedexpressivehumanoid,chen2025gmtgeneralmotiontracking,he2025asapaligningsimulationrealworld}.
Larger motion collections broaden the range of behaviors a single policy tracks~\cite{liao2025beyondmimicmotiontrackingversatile,luo2026sonicsupersizingmotiontracking,zeng2026scalingbehaviorfoundationmodel}, and SuperMimic shares a differentiable dynamics model across motions to improve training efficiency~\cite{liao2026supermimicscalinghumanoidwholebody}.
Sparse and masked commands reduce the pose information required at inference~\cite{tessler2024maskedmimicunifiedphysicsbasedcharacter,he2024omnih2ouniversaldexteroushumantohumanoid,he2025hoverversatileneuralwholebody,tessler2026metatronpromptablewholebodyexecution}.
Workhorse uses this property to guide loco-manipulation from predicted link trajectories~\cite{hu2026workhorselearningrobustwholebody}.

Even for a fixed set of body targets, the deviations that matter depend on the task.
World-frame goals and measured pose errors help recover from drift during precise interaction~\cite{cao2026hiwethierarchicalworldframeendeffector,zhu2026clotclosedloopglobalmotion,seo2026precisese3endeffectortracking,robotics2026anchor1precisestable}.
Scene-conditioned imitation, retargeting, and residual control accommodate changes in contact geometry~\cite{allshire2025visualimitationenablescontextual,yang2026omniretargetinteractionpreservingdatageneration,zhao2025resmimicgeneralmotiontracking}.
SteerWBC ties precision supervision to the subset of keypoints specified by the command~\cite{zhang2026steerwbcprecisesteerablewholebody}.
In StickRUA, the agent writes all six trajectories in a common format across tasks. StickMimic adapts the feedback and training objective to how the motion is executed.
A target thus remains part of the movement even when the policy receives no explicit error for it.

\section{Method}
\label{sec:method}

\begin{figure*}[t]
  \centering
  \includegraphics[width=\textwidth]{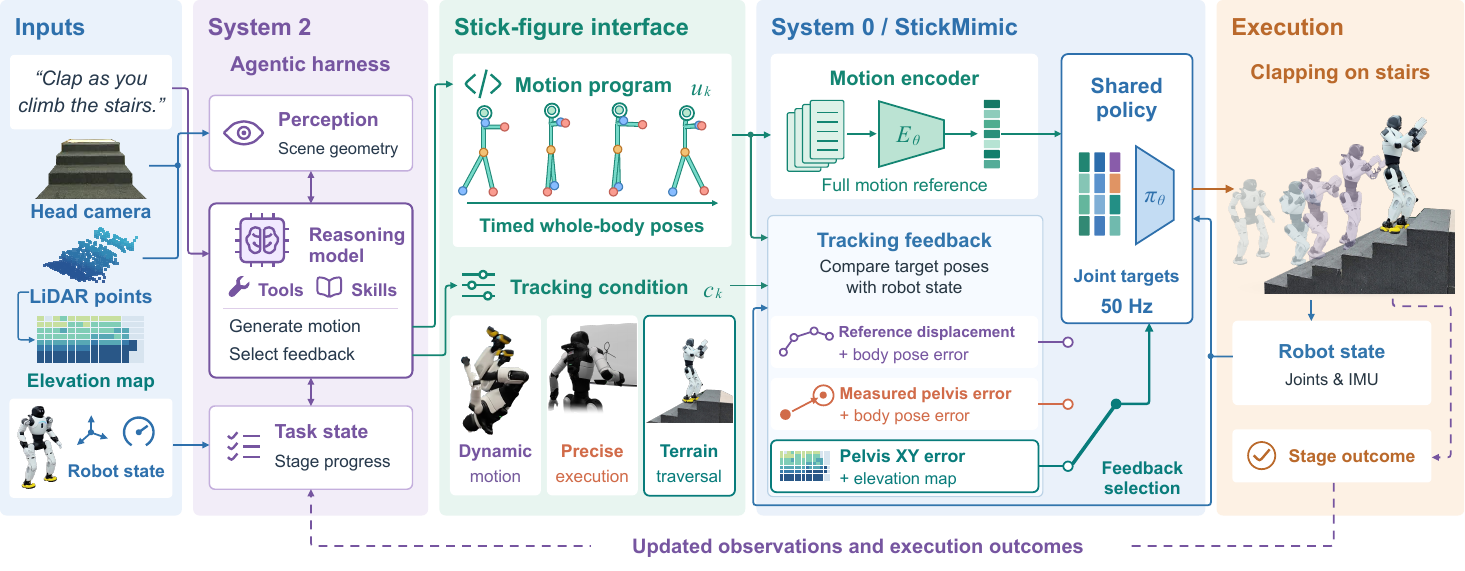}
  \vspace{-2pt}
  \caption{\textbf{StickRUA overview.} System~2 uses perception tools and motion generation skills to interpret the instruction and scene, generate a motion program $u_k$, and select a tracking condition $c_k$. StickMimic (System~0) combines all six pose trajectories with the selected feedback to generate joint targets at 50\,Hz. The agent uses each stage's outcome to plan the next.}
  \label{fig:framework}
  \vspace{-3pt}
\end{figure*}

StickRUA turns an instruction into a sequence of motion programs grounded in the scene (Figure~\ref{fig:framework}).
A frozen reasoning model generates each program from onboard observations and the progress of the task.
A single learned policy, StickMimic, executes the program at 50\,Hz.
This division lets the agent reason about the timing of an entire movement while the policy responds to contact and balance disturbances every 20\,ms.

\subsection{Agentic whole-body control}
\label{sec:harness}

The StickRUA harness gives the reasoning agent (System~2) access to perception tools, motion generation skills, and execution feedback.
Given an instruction $g$, the agent identifies task stages and an observable goal for each stage.
At stage $k$, it uses the current observations $o_k$ and task state $h_k$ to determine which measurements it needs and how the body should move.
The task state records the current goal, the task origin, and the measured path when localization is available.

\begin{figure}[t]
  \centering
  \includegraphics[width=\columnwidth,trim=0 50bp 0 16bp,clip]{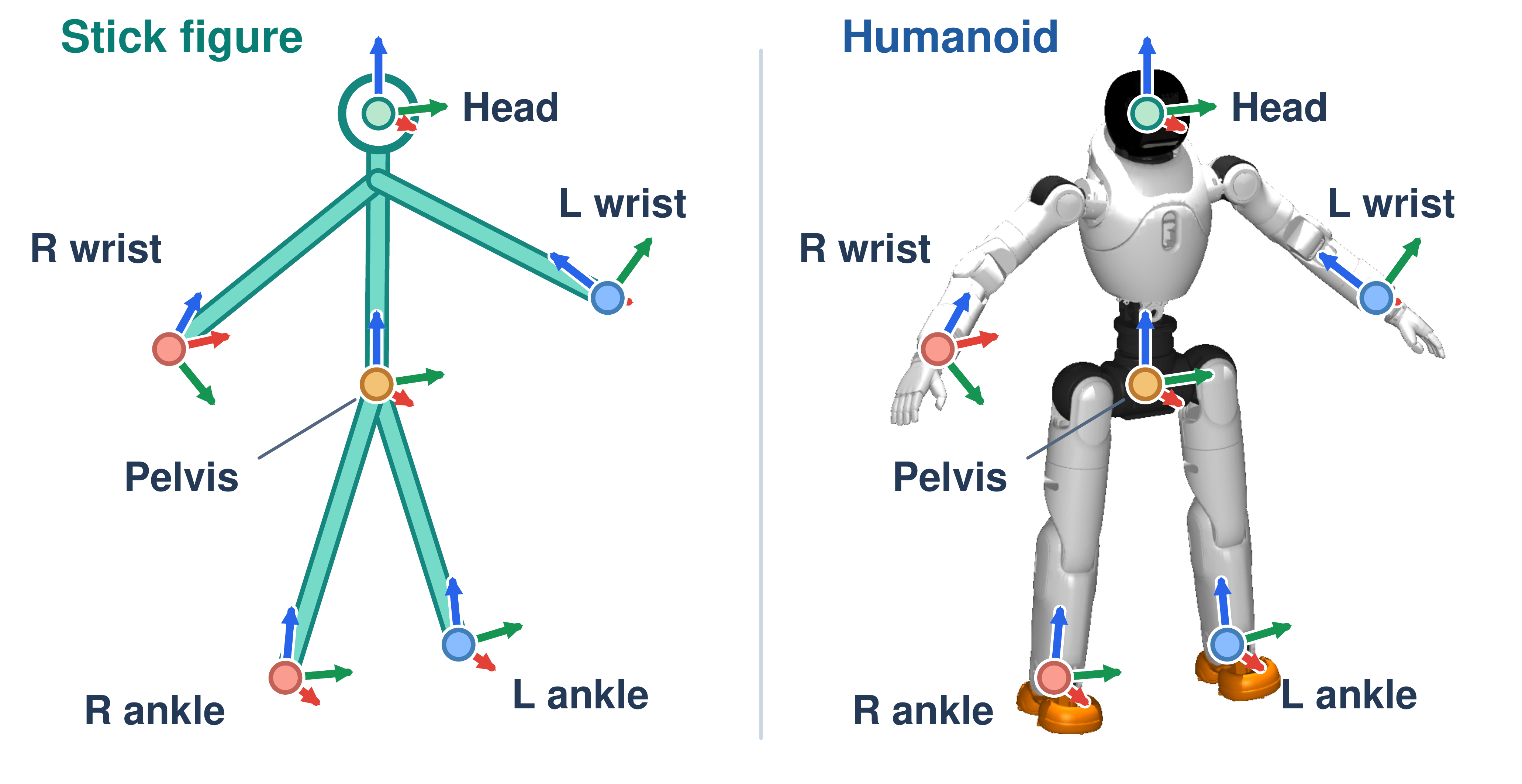}
  \vspace{-2pt}
  \caption{\textbf{From stick figure to humanoid.} Matching dots mark the head, pelvis, wrists, and ankles. Red, green, and blue arrows show the local $x$, $y$, and $z$ axes. The policy combines these six target poses with robot state to control the whole body.}
  \label{fig:frames}
  \vspace{-3pt}
\end{figure}

\paragraph{Stick-figure commands.}
At stage $k$, the agent specifies a motion program $u_k$ and a tracking condition $c_k$.
A compiler $\mathcal C$ converts the program into a sequence of poses $\mathcal R_k$ for the pelvis, head, wrists, and ankles (Figure~\ref{fig:frames}).
Writing $\mathcal B$ for these six body parts and $T_k$ for the number of control steps, we have
\begin{equation}
 \mathcal R_k=\mathcal C(u_k)=(P_t)_{t=0}^{T_k-1},\quad
 P_t=\big((p_t^i,R_t^i)\big)_{i\in\mathcal B}.
 \label{eq:interface}
\end{equation}
Each pose comprises a position $p_t^i\in\mathbb R^3$ and rotation $R_t^i\in\mathrm{SO}(3)$.
The six trajectories share a clock and a coordinate frame fixed at the start of the motion.
This gives the agent control over the timing of each body target while leaving joint coordination and balance to StickMimic (System~0).

\paragraph{Perception tools.}
The agent identifies target objects in the head camera image.
To ground them in the motion frame, the harness projects synchronized LiDAR returns into the image and supports two queries.
A \emph{region query} returns a metric surface position for an image region selected by the agent.
For a bimanual lift, the agent uses the near face of the object to set the approach distance and its visible sides to place the wrists.
A \emph{scene query} returns the vertical extent of occupied voxels in each horizontal cell.
The agent uses these measurements to plan a route and determine where the torso must turn or the head must lower for clearance.
The harness retains the underlying voxels to estimate possible contact between the proposed motion and visible surfaces.

\paragraph{Motion generation skills.}
The agent controls the spatial path of a body part by specifying timed pose keyframes.
For contact motions, it specifies fingertip and palm directions, which an orientation tool converts to wrist rotations.
A waypoint fixed in the motion frame remains stationary as the pelvis moves.

System~2 generates the trajectories for highly dynamic motions as well.
For some movements, it consults a read-only library of basic motion examples with timed poses and support phases.
The library provides examples at inference time. It exposes no command to play a stored clip. System~2 writes the task-specific keyframes, and the compiler interpolates them.
For a backflip followed by a celebration, the agent uses the timing of a basic flip to place takeoff and landing keyframes.
Since the initial and final orientations nearly coincide, it specifies intermediate rotations to preserve the full turn during interpolation.
It then schedules both wrists to rise after landing.

For gestures synchronized with locomotion, the agent supplies waypoints, headings, and speed to a gait skill.
The skill constructs alternating support and swing phases and returns the gait duration, pelvis path, and headings at intermediate times.
The agent then places wrist keyframes on this time axis in the moving pelvis frame.
For a wrist offset $d_t^i$ in the reference heading frame, the compiler computes
\begin{equation}
 p_t^i=p_t^b+Y_t^{\rm ref}d_t^i,
 \label{eq:wrist}
\end{equation}
where $b$ indexes the pelvis and $Y_t^{\rm ref}$ is its reference yaw rotation.
This parameterization preserves the timing and direction of a gesture relative to the body through turns.
The compiler combines the wrist motion with the planned pelvis and ankle trajectories.
It samples the resulting reference at 50\,Hz and checks pose formats, rotations, and inter-frame velocities.
If a velocity limit is exceeded, the compiler identifies the body part and time interval for the agent to revise before execution.

\paragraph{Closed-loop execution.}
The agent specifies how the policy should track the program for the duration of the stage.
Precise tracking anchors motion to a surface or object. Dynamic tracking follows body configuration and reference displacements without relying on global localization. Terrain tracking adapts a nominal gait to stairs or slopes.
The harness dispatches $(\mathcal R_k,c_k)$ and returns fresh observations and measured displacement when available.
The agent checks the stage goal and updates its spatial plan.
If the target is occluded, it changes viewpoint and repeats its queries before advancing to the next stage.
For a return instruction, it reverses the measured outbound path and checks the resulting waypoints against the current scene.
\subsection{StickMimic}
\captionsetup{skip=4pt}
\setlength{\abovedisplayskip}{4pt plus 1pt minus 2pt}
\setlength{\belowdisplayskip}{4pt plus 1pt minus 2pt}
\label{sec:stickmimic}

\begin{figure*}[t]
  \centering
  \includegraphics[width=0.96\textwidth]{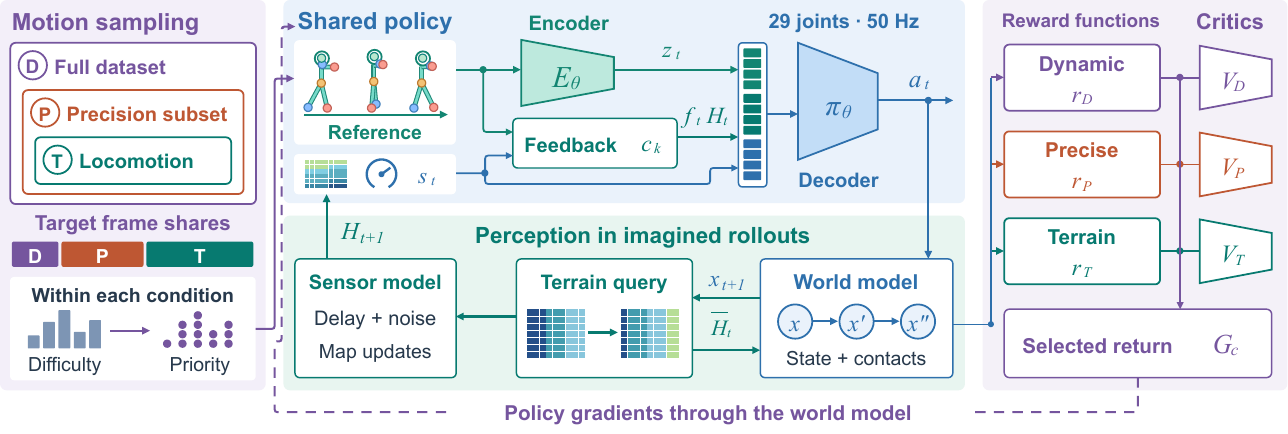}
  \vspace{-2pt}
  \caption{\textbf{StickMimic training and inference.} Dynamic (D), precise (P), and terrain (T) tracking share a policy (blue) but use separate rewards and critics. During training, the world model predicts where to sample terrain for the next observation. At inference, $c_k$ selects feedback while the encoder retains all six trajectories.}
  \label{fig:stickmimic}
  \vspace{-3pt}
\end{figure*}

StickMimic encodes the six trajectories in $\mathcal R_k$ under every tracking condition (Figure~\ref{fig:stickmimic}). The agent sets $c_k$ to determine which deviations the policy observes and whether it receives terrain measurements.

\paragraph{Motion encoding and conditioned tracking.}
The encoder samples ten frames at 100\,ms intervals.
We express positions relative to the horizontal position and yaw of the first reference pelvis in the window, retaining absolute height. We use the first two columns of each rotation relative to the measured pelvis orientation.
At a control rate of 50\,Hz, the resulting 540 inputs yield
\begin{equation}
 z_t=E_\theta\big((P_{t+5j})_{j=0}^{9}\big)\in\mathbb R^{32}.
\end{equation}
A second path compares the current robot state with four consecutive reference frames at 20\,ms intervals, supplying short-term corrections while $z_t$ represents the upcoming motion.

Let $Y_t$ be the measured heading rotation and $\tilde p_t^b$ the pelvis position used as the translation origin.
For $j=0,\ldots,3$, the pelvis error in heading coordinates is
\begin{equation}
 e^b_{t,j}=Y_t^\top(p^b_{t+j}-\tilde p_t^b).
 \label{eq:root}
\end{equation}
For $i\ne b$, forward kinematics with measured joint angles and inertial orientation gives the pelvis-relative displacement $\hat d_t^i$ in world axes and orientation $\hat R_t^i$.
The position and orientation errors are
\begin{align}
 e^i_{t,j}&=Y_t^\top\!\left[(p^i_{t+j}-p^b_{t+j})-\hat d_t^i\right],\\
 \omega^i_{t,j}&=\mathrm{Log}\!\left((\hat R_t^i)^\top R^i_{t+j}\right),
\end{align}
where $\mathrm{Log}$ returns the axis-angle vector.
Subtracting the reference pelvis position isolates body configuration from global drift, which enters only through Eq.~\eqref{eq:root}.

The tracking condition determines which of these signals enter the policy.
For \emph{dynamic motion} (D), we set $\tilde p_t^b=p_t^b$.
Equation~\eqref{eq:root} then gives zero at $j=0$ and the next three reference displacements at $j>0$.
Measured body pose errors remain active and the elevation input is zero.
For \emph{precise execution} (P), the localized pelvis position supplies $\tilde p_t^b$.
We retain all pose errors and use elevation when available.
For \emph{terrain traversal} (T), we retain only the horizontal components of the localized pelvis error and supply a heading-aligned elevation grid relative to the torso.

We zero inactive components and concatenate the four error blocks with localization validity and age to form $f_t$.
The state $s_t$ combines ten frames of proprioception, ankle kinematics, and past actions with reference foot support and relative pelvis orientations. With a $21\times33$ local elevation grid $H_t$ (zero when unavailable), the decoder produces 29 joint targets at 50\,Hz,
\begin{equation}
 a_t=\pi_\theta(z_t,s_t,f_t,H_t).
 \label{eq:decoder}
\end{equation}
Two programs may specify the same stair ascent with different clapping rhythms. With the same observation history, changing only the wrist trajectories leaves $s_t$, $f_t$, and $H_t$ unchanged under T. Only $z_t$ carries the requested change in timing to the policy, even though the wrist errors are masked.

We clip pelvis errors to $[-1,1]$\,m in D and P. In P and T, we scale them by $v_t(1-\alpha_t^2)$ using localization validity $v_t$ and normalized age $\alpha_t\in[0,1]$.
\paragraph{Training across tracking conditions.}
\label{sec:training}
Masking foot errors alone is insufficient if the reward still penalizes lifting a foot above its reference. We pair each condition with a reward $r_c$ and critic $V_c$, sharing the policy and differentiable world model.

Our motion corpus contains approximately 176,000 candidate clips from sources including BONES-SEED~\cite{bones2026seed}, MotionDecode~\cite{chingmu2026motiondecode}, and AMASS~\cite{mahmood2019amass}. Dynamic tracking spans the full motion range. Precise tracking excludes pelvis inversions and displacements exceeding 0.50\,m horizontally or 0.30\,m vertically in 0.2\,s. Terrain tracking further selects sustained locomotion with foot support for slopes and stairs. We match the initial pelvis position in the horizontal plane and ground the feet. Within each condition, we prioritize segments with larger tracking errors. For P and T, we mask ineligible segments and mix the base sampling distribution, the current difficulty distribution, and its exponential moving average in proportions of 50\%, 40\%, and 10\%. The moving average assigns weight 0.001 to the latest distribution. We then upweight segments preceding failures and sample a start frame from a window of up to 50 frames.

Following SuperMimic~\cite{liao2026supermimicscalinghumanoidwholebody}, we fit a world model on eight-step simulator sequences and differentiate through imagined rollouts. Each control cycle spans ten 2\,ms simulation steps with command delays of 0, 20, or 40\,ms.
Let $x_t$ denote the physical state, $b_t$ the contact estimates, and $\mathcal T$ the terrain.
A query $Q$ samples a local grid at the predicted torso pose.
The dynamics model $F_\phi$ updates motion and contact jointly,
\begin{align}
 \bar H_t &= Q(\mathcal T,x_t),\\
 (x_{t+1},b_{t+1})&=F_\phi(x_t,b_t,a_t,a_{t-1},\bar H_t).
\end{align}
The policy receives delayed, noisy scans with simulated dropouts. Predicted states update localization and proprioceptive history.
The condition remains fixed during each rollout and selects a critic $V_c$ matched to $r_c$.
For a rollout of length $L$ without early termination, the return with discount $\gamma$ is
\begin{equation}
 G_c=\sum_{\ell=0}^{L-1}\gamma^\ell r_{c,t+\ell}
       +\gamma^L V_c(x_{t+L}).
\end{equation}
Let $q_c$ and $p_c$ denote the motion and terrain distributions under condition $c$.
The shared parameters $\theta$ of $E_\theta$ and $\pi_\theta$ maximize
\begin{equation}
 J(\theta)=\sum_{c\in\{\mathrm D,\mathrm P,\mathrm T\}}\lambda_c
 \mathbb E_{\mathcal R\sim q_c,\,\mathcal T\sim p_c}
 [G_c(\theta;\mathcal R,\mathcal T)].
 \label{eq:joint}
\end{equation}
Each critic fits returns for its condition. We use $L=32$ and $\gamma=0.99$. The final target frame shares for D, P, and T are 20\%, 35\%, and 45\%, with separate objective weights $\lambda=(0.25,0.35,0.40)$.

The encoder and decoder each have hidden widths $(2048,1024,512,256)$. Each critic uses $(256,128)$ and the world model uses three 1024-unit layers. We use eight NVIDIA H20 GPUs, each with 2,048 environments and actor and world model batches of 512 and 256. The main training run spans 50,000 iterations. We use Adam for the critics and a hybrid Muon--Adam optimizer for the actor and world model, with initial learning rates of $5\times10^{-5}$ and $2\times10^{-4}$, respectively.
\begin{figure}[t]
  \centering
  \includegraphics[width=0.96\columnwidth,trim=0 12bp 0 6bp,clip]{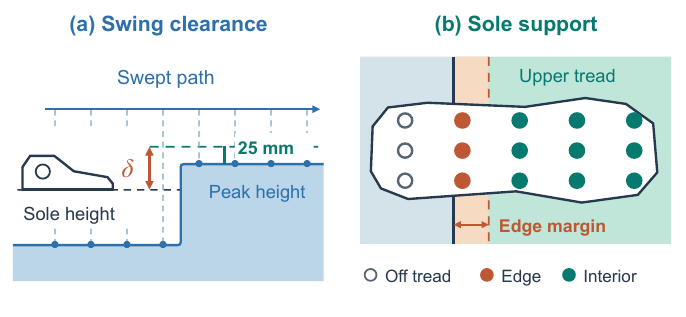}
  \vspace{-2pt}
  \caption{\textbf{Foot clearance and support on stairs.} (a) The deficit $\delta$ measures how far the sole falls below the highest obstacle plus 25\,mm. (b) Support on one tread excludes overhanging points and discounts those near the edge.}
  \label{fig:footrewards}
  \vspace{-3pt}
\end{figure}

\paragraph{Condition-specific rewards.}
All conditions penalize abrupt actions and joint limit violations. Dynamic and precise tracking share a whole-body imitation reward. We align the reference to the robot's horizontal pelvis position and heading while preserving reference height. Let $E_p,E_R,E_v,E_\omega$ denote mean squared errors in position, rotation angle, linear velocity, and angular velocity over tracked links after alignment. We score pelvis position and orientation separately in the world frame using squared errors $E_{bp}$ and $E_{bR}$. With $K_i=\exp(-E_i/\sigma_i^2)$, the tracking reward is
\begin{equation}
 r_{\rm body}=K_p+K_R+K_v+K_\omega+\tfrac12(K_{bp}+K_{bR}).
 \label{eq:bodyreward}
\end{equation}
Precise tracking includes the head in the link averages. Alignment removes horizontal drift from the link errors, so we also supervise world-frame positions. For position errors $e_i=\|\hat p_t^i-p_t^i\|$ in meters and $e_*=\max_{i\in\mathcal B} e_i$, we use
\begin{equation}
 r_{\rm pos}=\frac{0.75}{5}\sum_{i\in\mathcal B\setminus\{b\}}
 e^{-(e_i/0.08)^2}
 +\frac{0.60}{\sqrt{1+(e_*/0.08)^2}}.
 \label{eq:posreward}
\end{equation}
The first term tracks the wrists, ankles, and head. The second keeps a large error at any one of the six targets from being masked by accurate tracking elsewhere.

A wrist may reach its target with the palm facing away from the surface. Precise tracking therefore adds world-frame wrist orientation supervision to whole-body imitation. For wrist $i\in\mathcal W=\{L,R\}$, let $\xi_i=\tfrac12\|\hat R_t^i-R_t^i\|_F^2$. We reward
\begin{equation}
 r_{\rm wrist}=\frac14\sum_{i\in\mathcal W}
 \left(1-\frac{\xi_i}{4}+\frac{1}{\sqrt{1+\xi_i/\sigma_{\rm w}^2}}\right).
 \label{eq:wristreward}
\end{equation}
The alignment term covers a broad angular range. The second term emphasizes small errors, with $\sigma_{\rm w}=2\sin(10^\circ)$ corresponding to a $20^\circ$ rotation error.
We weight $r_{\rm wrist}$ by $3.0$. We also reward reductions in horizontal pelvis drift, agreement with reference foot contacts, and low stance-foot speed.

On terrain, we reward upper-body imitation and route progress, measuring body height above local ground. We sweep five sole points toward their upcoming horizontal targets during swing (Figure~\ref{fig:footrewards}a).
Let $h_{\max}$ denote the maximum terrain height along this sweep and $z_{\min}$ the height of the lowest sole point.
With lengths in meters, the clearance deficit $\delta$ and its penalty are
\begin{align}
 \delta &= [h_{\max}+0.025-z_{\min}]_+,\\
 C_{\rm clear} &= w_{\rm swing}(1-w_{\rm land})
 \big(1-\exp[-(\delta/0.12)^2]\big).
\end{align}
Here, $[x]_+=\max(x,0)$.
The swing weight $w_{\rm swing}$ increases as the foot unloads.
The landing weight $w_{\rm land}$ relaxes the penalty during descent or contact when the foot has support and the path ahead is clear.

On stairs, each of $5\times3$ sole samples has ground height $g_i$ and horizontal distance $d_i$ to the nearest edge (Figure~\ref{fig:footrewards}b). Its weight $n_i$ falls linearly from one to zero for absolute vertical gaps of 12 to 40\,mm. We score support on a single tread by
\begin{equation}
 S=\max_j\frac{1}{15}\sum_{i=1}^{15} n_i
 \min\!\left(1,\frac{d_i}{0.025}\right)
 \mathbf{1}\{|g_i-g_j|\leq 0.025\}.
\end{equation}
On slopes, we instead average proximity weights using distances normal to the surface.
A planted foot incurs a penalty proportional to $(1-S)^2$, together with penalties for slip and riser contact.

\section{Experiments}
\label{sec:experiments}

\begin{table*}[t]
\centering
\caption{\textbf{Whole-body task success in simulation (\%).} Each method runs five trials for each of 30 tasks per category. Overall success averages the six categories. Dark and light blue denote the best and second-best results. RUA rows use the StickRUA harness with a controller-specific adapter.}
\label{tab:simulation}
\fontsize{8}{9.4}\selectfont
\setlength{\tabcolsep}{3pt}
\begin{tabular*}{\textwidth}{@{\extracolsep{\fill}}lrrrrrrr@{}}
\toprule
& \multicolumn{6}{c}{Task category} & \\
\cmidrule(lr){2-7}
Method & Precision & Perception & Interaction & Terrain & Dynamic & Composite & Overall \\
\midrule
$\lambda_0$ + SONIC~\cite{humano2026lambda,luo2026sonicsupersizingmotiontracking} & 0.0 & 0.0 & 0.0 & 0.0 & 0.0 & 0.0 & 0.0 \\
HuGo + SONIC~\cite{choi2026hugollmswholebodypolicy,luo2026sonicsupersizingmotiontracking} & 30.0 & 52.0 & 16.0 & 16.7 & 4.0 & 19.3 & 23.0 \\
\midrule
RUA + SONIC~\cite{luo2026sonicsupersizingmotiontracking} & 38.7 & 77.3 & 16.7 & 16.7 & 5.3 & 24.7 & 29.9 \\
RUA + METATRON~\cite{tessler2026metatronpromptablewholebodyexecution} & 30.7 & 61.3 & 40.7 & 23.3 & 38.7 & 6.7 & 33.6 \\
RUA + ScaleBFM~\cite{zeng2026scalingbehaviorfoundationmodel} & 76.0 & 86.7 & 54.0 & 36.7 & \cellcolor[RGB]{219,238,250}43.3 & \cellcolor[RGB]{219,238,250}44.0 & \cellcolor[RGB]{219,238,250}56.8 \\
RUA + SteerWBC~\cite{zhang2026steerwbcprecisesteerablewholebody} & \cellcolor[RGB]{219,238,250}94.0 & \cellcolor[RGB]{219,238,250}93.3 & \cellcolor[RGB]{219,238,250}71.3 & 22.0 & 3.3 & 30.7 & 52.4 \\
RUA + InterTrack~\cite{cheng2026gigabrainwbc} & 82.7 & 46.0 & 22.0 & \cellcolor[RGB]{219,238,250}52.0 & 30.7 & 30.0 & 43.9 \\
\midrule
\textbf{StickRUA} & \cellcolor[RGB]{148,199,236}\textbf{98.0} & \cellcolor[RGB]{148,199,236}\textbf{94.0} & \cellcolor[RGB]{148,199,236}\textbf{88.0} & \cellcolor[RGB]{148,199,236}\textbf{89.3} & \cellcolor[RGB]{148,199,236}\textbf{95.3} & \cellcolor[RGB]{148,199,236}\textbf{86.7} & \cellcolor[RGB]{148,199,236}\textbf{91.9} \\
\bottomrule
\end{tabular*}
\vspace{-3pt}
\end{table*}

\subsection{Benchmark and evaluation}

\begin{figure}[t]
 \centering
 \includegraphics[width=\columnwidth]{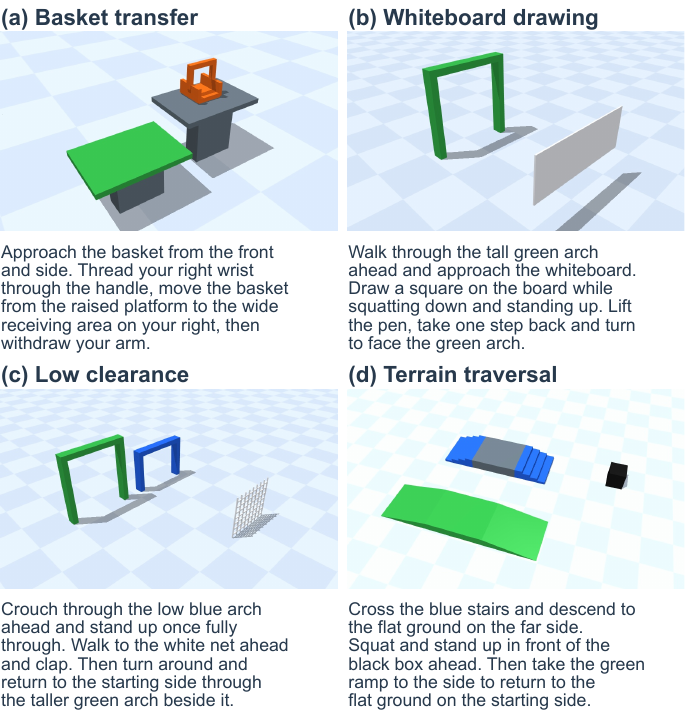}
 \vspace{-2pt}
 \caption{\textbf{Benchmark tasks in MuJoCo.} Each panel pairs an initial scene with the full English instruction given to the agent. The agent must infer how to (a) engage the basket handle, (b) coordinate drawing with a squat, (c) clear the low arch, and (d) traverse stairs and a ramp.}
 \label{fig:benchmark_scenes}
 \vspace{-3pt}
\end{figure}

We train a separate StickMimic policy for each platform, a Unitree G1 in MuJoCo and an AGIBOT X2 on hardware. Each policy serves all tasks.
The simulation benchmark contains 180 instruction--scene pairs, 30 per category. Some terrain instructions recur across layouts.
Each method receives an English instruction and initial sensor observations and generates its own commands.
The six categories describe task goals. Tracking conditions govern execution and may vary across stages of a single task.
Figure~\ref{fig:benchmark_scenes} shows representative scenes and instructions.

In simulation, each method runs five trials per pair with small random perturbations to the initial position and heading.
On hardware, we test 30 instructions per category twice each. The agent generates a fresh motion program for each trial. Only autonomous completion counts as success. Safety stops and human intervention count as failures, with no retries.
Success requires meeting all predefined task-specific criteria, including those for every stage of a composite task. For the basket task in Figure~\ref{fig:benchmark_scenes}a, the basket must reach the receiving area and the arm must clear the handle. Experts verify the executed outcome against the criteria.
We average success over the six equally weighted categories.

\begin{table*}[t]
\centering
\caption{\textbf{Ablations in simulation (\%).} Each reported category uses 150 trials. Fixed precise tracking uses the same trained policy at every stage with $c_k=\mathrm{P}$. We evaluate stage feedback on composite tasks.}
\label{tab:ablations}
\fontsize{8}{9.4}\selectfont
\setlength{\tabcolsep}{3pt}
\begin{tabular*}{\textwidth}{@{\extracolsep{\fill}}lrrrrrrr@{}}
\toprule
& \multicolumn{6}{c}{Task category} & \\
\cmidrule(lr){2-7}
Variant & Precision & Perception & Interaction & Terrain & Dynamic & Composite & Overall \\
\midrule
\textbf{StickRUA (Astra 6.3)} & 98.0 & 94.0 & 88.0 & 89.3 & 95.3 & \cellcolor[RGB]{148,199,236}\textbf{86.7} & \cellcolor[RGB]{148,199,236}\textbf{91.9} \\
Without geometry queries & 98.0 & 50.0 & 34.7 & 70.0 & 95.3 & 36.7 & 64.1 \\
Without stage feedback & --- & --- & --- & --- & --- & 57.3 & --- \\
Fixed precise tracking & 98.0 & 94.0 & 88.0 & 49.3 & 53.3 & 46.7 & 71.6 \\
Without terrain foot rewards & 98.0 & 93.3 & 87.3 & 63.3 & 90.7 & 66.7 & 83.2 \\
Shared critic & 90.0 & 88.0 & 80.0 & 77.3 & 88.0 & 70.0 & 82.2 \\
Sol 6.2 reasoning model & 78.7 & 83.3 & 86.7 & 76.0 & 90.0 & 73.3 & 81.3 \\
\bottomrule
\end{tabular*}
\vspace{-3pt}
\end{table*}

\subsection{Simulation comparisons}

StickRUA and all RUA baselines use Astra 6.3 with the same task decomposition, perception tools, basic motion examples, and stage feedback. We implement each controller's native command interface through a dedicated adapter.
We also evaluate two alternative command generators with SONIC~\cite{luo2026sonicsupersizingmotiontracking}. The $\lambda_0$ policy predicts SONIC motion tokens and hand targets from images, language, and robot state~\cite{humano2026lambda}. HuGo generates executable code that maps the current state to velocity, heading, hand targets, and pelvis height~\cite{choi2026hugollmswholebodypolicy}.

For RUA + SONIC, the adapter derives wrist and head targets and pelvis commands from the agent's reference. The SONIC planner generates the foot trajectory. RUA + METATRON supplies either skill parameters or time-indexed body goals~\cite{tessler2026metatronpromptablewholebodyexecution}. RUA + ScaleBFM and RUA + SteerWBC use six- and eleven-frame windows, respectively, for the selected keypoints~\cite{zeng2026scalingbehaviorfoundationmodel,zhang2026steerwbcprecisesteerablewholebody}. Our adapter for InterTrack~\cite{cheng2026gigabrainwbc} uses differential inverse kinematics without explicit foot contact constraints. StickMimic receives all six pose trajectories and the selected tracking condition.

StickRUA achieves 91.9\% overall success (Table~\ref{tab:simulation}). Even choosing the highest-scoring baseline separately for each category in hindsight yields 66.3\%. The largest differences arise on dynamic, terrain, and composite tasks. Perception differs by just one successful trial from RUA + SteerWBC. With only 73 failures, StickRUA succeeds at least four times on at least 144 of 180 pairs. The 511 successes of RUA + ScaleBFM allow at most 127 such pairs.

With SONIC, the StickRUA harness improves perception success over HuGo from 52.0\% to 77.3\%, yet both systems achieve at most 5.3\% on dynamic tasks. Both delegate foot motion to the planner, limiting how directly the agent specifies takeoff and landing. The $\lambda_0$ policy produces movement but completes no task in zero-shot transfer. These comparisons measure complete systems, including the information each adapter preserves.

\begin{table}[t]
\centering
\caption{\textbf{Whole-body task success on the physical robot.} The same StickMimic policy executes all six categories.}
\label{tab:x2}
\small
\begin{tabular*}{\columnwidth}{@{\extracolsep{\fill}}lr@{}}
\toprule
Task category & Success (\%) \\
\midrule
Precision & 93.3 \\
Perception & 88.3 \\
Object interaction & 76.7 \\
Terrain traversal & 83.3 \\
Dynamic motion & 86.7 \\
Composite tasks & 70.0 \\
\midrule
Overall & 83.1 \\
\bottomrule
\end{tabular*}
\vspace{-3pt}
\end{table}

\subsection{Ablations}
\label{sec:ablations}

Geometry queries and stage feedback affect different decisions in motion generation (Table~\ref{tab:ablations}). With RGB alone, interaction success falls from 88.0\% to 34.7\%. Recognizing a basket leaves the agent to estimate how far to reach through its handle. Planning all stages from the initial observation reduces composite success from 86.7\% to 57.3\%. Reobserving after an approach lets the agent place the wrists relative to the object from the actual stopping position. Replacing Astra 6.3 with Sol 6.2 affects precision most.

To isolate the effect of the agent's choice of tracking condition at inference, we fix $c_k=\mathrm{P}$ for every stage while keeping the trained weights, six-pose interface, and agent tools unchanged. Overall success falls from 91.9\% to 71.6\%, with no change in precision, perception, or interaction. On terrain, success drops from 89.3\% to 49.3\% even though both P and T use available elevation measurements. Under P, stepping onto a higher tread introduces an ankle error relative to the level-ground gait. T retains horizontal pelvis feedback while allowing foot placement to adapt to local elevation. 

Dynamic success falls from 95.3\% to 53.3\%. Only eight of the 30 instructions include a flip, so at least 23 of the 63 additional successes come from other tasks, including jumps, push-ups, and crawling. These differences reflect both the feedback and the motion distribution learned under each condition. On composite tasks, fixed tracking reduces success from 86.7\% to 46.7\%. Crossing stairs and then approaching an object requires the agent to adapt both its plan to the observed outcome and its tracking condition to the demands of each stage.

We also examine how the training objectives and value functions support a single policy across conditions. Removing the terrain foot rewards reduces terrain success from 89.3\% to 63.3\%, indicating that relaxing ankle tracking alone is insufficient for reliable foot placement. Replacing the separate critics with a shared critic of the same hidden widths and a one-hot condition indicator reduces overall success from 91.9\% to 82.2\%. Separate critics add training capacity while leaving the deployed policy architecture unchanged.

\subsection{Real-world execution}

One policy achieves 83.1\% success on hardware (Table~\ref{tab:x2}). Each success requires a freshly generated program, so this bound covers both planning and execution. Success exceeds 80\% in precision, perception, terrain traversal, and dynamic motion. 
Object interaction and composite tasks account for 32 of the 61 failures despite comprising only a third of the trials. Interaction success falls to 76.7\% compared with 93.3\% for precision tasks. Accurate body motion alone does not guarantee the desired object displacement, which also depends on contact with the object. Composite success is lowest at 70.0\%. In a multi-stage task, reaching the intended location still leaves the next action sensitive to the final body pose. An approach may leave too little room to turn or place the target beyond reach.

\section{Conclusion}
\label{sec:conclusion}

StickRUA lets a reasoning agent program whole-body motion directly from an instruction and onboard observations. The agent uses scene geometry to place body targets and revises later motions from observed outcomes. StickMimic executes these programs with a single policy that adapts to the physical demands of each stage. Simulation results show the largest gains on terrain, dynamic, and composite tasks. On hardware, StickRUA achieves 83.1\% success across six categories. Improving contact accuracy and recovery across stages remains an open problem.

\clearpage
\bibliographystyle{icml2027}
\bibliography{references}

\end{document}